\documentclass[11pt]{article}

\usepackage[final]{acl}

\usepackage{times}
\usepackage{latexsym}

\usepackage[T1]{fontenc}

\usepackage[utf8]{inputenc}

\usepackage{microtype}

\IfFileExists{inconsolata.sty}{\usepackage{inconsolata}}{}

\usepackage{graphicx}
\usepackage{amsmath} 
\usepackage{booktabs}
\usepackage{xcolor}
\usepackage{graphicx}
\usepackage{hyperref}
\usepackage{fontawesome5}
\usepackage{simpleicons}

\definecolor{hfcolor}{HTML}{FFCC4D}

\providecommand{\cdboriginal}[1]{}

\DeclareRobustCommand{\benchmarkyes}{%
  \makebox[.73em][l]{%
    \kern.06em\rlap{\raisebox{.35em}{\rotatebox[origin=l]{-48}{\rule{.30em}{.08em}}}}%
    \kern.20em\raisebox{.13em}{\rotatebox[origin=l]{48}{\rule{.55em}{.08em}}}}}
\DeclareRobustCommand{\benchmarkno}{%
  \makebox[.73em][l]{%
    \kern.17em\rlap{\raisebox{.12em}{\rotatebox[origin=l]{45}{\rule{.55em}{.08em}}}}%
    \raisebox{.51em}{\rotatebox[origin=l]{-45}{\rule{.55em}{.08em}}}}}

\title{Benchmarking Chinese Database Question Answering from Source Discovery to Final Answers}

\author{
Bo Li\textsuperscript{\rm 1,2},
Mingda Wang\textsuperscript{\rm 3},
Shikun Zhang\textsuperscript{\rm 1},
Wei Ye\textsuperscript{\rm 1}\thanks{Corresponding author}
\\
\textsuperscript{\rm 1} National Engineering Research Center for Software Engineering, Peking University \\
\textsuperscript{\rm 2}School of Computer Science, Peking University \\
\textsuperscript{\rm 3} School of Health Sciences and Biomedical Engineering, Hebei University of Technology\\
\texttt{deepblue.lb@gmail.com, wye@pku.edu.cn}\\
\faGithub\ \href{https://github.com/WisdomShell/CDBFlow}{WisdomShell/CDBFlow}
{\color{hfcolor}\simpleicon{huggingface}}\
\href{https://huggingface.co/collections/WisdomShell/cdbflow}{HuggingFace Model}
}

\begin{document}
\maketitle
\begin{abstract}
Database question answering lets users analyze structured data in natural language. A system must find the relevant data, perform the analysis, and report what the evidence supports. We introduce the Chinese Database Question Answering Workflow (CDBFlow) benchmark. Given a Chinese question, systems select databases and tables from the full catalog. CDBFlow organizes about 7.89 million rows of public data into 152 tables in 14 SQLite databases. It contains 40,000 training examples and 1,000 test questions on held-out reference tables. The questions cover single-table, within-database multi-table, and cross-database analyses, as well as unanswerable requests. The ground-truth annotations identify the source tables and analysis steps. They include executable reference SQL, intermediate query results, and a Chinese reference answer. Across nine systems, the highest mean final-answer score is 55.21 out of 100. CDBFlow's step-level annotations make it possible to examine the evidence behind these scores. On some cross-database questions, replaying the reference SQL confirms that an alternative table can produce the same intermediate result. The recorded results also reveal cases where systems identify the right entities and then retrieve incorrect or incomplete values. For unanswerable questions, the annotations distinguish missing data from cases where available records cannot be linked as the question requires.
\end{abstract}

\section{Introduction}
\label{sec:introduction}

Database question answering lets users analyze structured data by asking questions in natural language. Users can summarize records, compare groups, and examine trends without knowing database schemas or query languages \citep{li2014nalir,iyer2017feedback,finegan2018textsql}. To answer correctly, a system must identify what the user wants to measure and determine whether the available data support the requested analysis \citep{dutta2026condabench,lai2026kramabench,lei2026dacomp}. English-language benchmarks cover cross-domain text-to-SQL, conversational querying, and unanswerable questions \citep{zhong2017seq2sql,yu2018spider,li2023bird,yu2019cosql,dong2025practiq}. Recent benchmarks also evaluate complex analyses and end-to-end data workflows \citep{maddela2025starqa,lei2025spider2,ma2026dab}. Public benchmarks for end-to-end database question answering remain comparatively limited in Chinese.

CSpider \citep{min2019cspider} and DuSQL \citep{wang2020dusql} provide cross-domain datasets for Chinese text-to-SQL. Falcon \citep{luo2025falcon} covers complex queries over enterprise schemas, and CHASE \citep{guo2021chase} covers questions that depend on context. These benchmarks provide the target database and leave table selection to the system. Their evaluation focuses on the generated SQL or its execution results. \textbf{In practice, users describe what they want to analyze, and the system decides which databases and tables to query. It performs the analysis and responds in Chinese, either reporting the results or explaining what evidence is missing.} Evaluating this workflow requires annotations that connect the relevant sources to the computation and the expected answer. For unanswerable questions, the annotations also identify the missing evidence.

We introduce the Chinese Database Question Answering Workflow (\textbf{CDBFlow}), a benchmark that covers the task from source discovery to final answers. Given a Chinese question, a system can inspect the descriptions and schemas of all tables in the catalog. It selects the relevant databases and tables, runs the analysis, and reports the result in Chinese. When the data are insufficient, it explains what evidence is missing. We collect public corporate disclosures and market data through AKShare and draw on Alibaba production cluster traces and Alibaba Cloud Tianchi datasets. We organize these data into 14 SQLite databases with 152 tables and about 7.89 million rows. We assign the reference tables to separate training and test splits before generating questions. CDBFlow contains 40,000 training examples and 1,000 test questions with held-out reference tables. The questions cover single-table, within-database multi-table, and cross-database analyses. Some require using earlier results in later calculations. In some answerable cross-database training questions, an intermediate result from one database guides a query to another. Unanswerable questions cover gaps in measures, time coverage, or links between sources.

CDBFlow pairs each answerable question with a Chinese reference answer and an executable reference solution. The solution identifies the source tables and records the purpose, SQL, and query result of each step. Researchers can replay the SQL on the same database snapshots to verify the intermediate results. Together, the intermediate results and the reference answer help distinguish retrieval or calculation errors from cases where a system obtains the correct results but leaves some out of its answer. For unanswerable questions, the annotations document the checks that establish the evidence gap and identify what is missing. This lets researchers assess whether a system identifies the actual reason the question cannot be answered.

Across nine systems, the best mean final-answer score is 55.21 out of 100. We use the reference annotations and execution logs of five text-to-SQL baselines to examine how the questions test source selection, computation, and evidence sufficiency. For a group of cross-database questions, replay verifies that a substitute table produces the same candidate list as the annotated table. The intermediate results also expose discrepancies in the values retrieved after the required entities have been selected. Among unanswerable cross-database questions, those with missing links often return rows that cannot establish the requested relationship. Our contributions are threefold.

\begin{itemize}
  \item \textbf{A Chinese database question answering benchmark built from public data.} We use 44 task templates to construct 40,000 training examples and 1,000 test questions. The questions cover single-table, within-database multi-table, and cross-database analyses, as well as requests with insufficient evidence.
  \item \textbf{Executable step-level annotations.} Reference solutions link the source tables and analysis steps to executable SQL, intermediate query results, and Chinese reference answers. For unanswerable questions, the annotations identify the missing evidence.
  \item \textbf{Diagnostic evaluation of the full question answering workflow.} We evaluate final answers and use the step-level annotations to verify alternative sources, link selected entities to their retrieved values, and examine distinct gaps in the evidence for unanswerable questions.
\end{itemize}

\section{The CDBFlow Benchmark}
\label{sec:benchmark}

\subsection{Task Definition}
\label{sec:task}
The system receives a Chinese question and can inspect the descriptions and schemas of all tables in the database catalog. It selects relevant databases and tables, then generates and executes SQL queries to address the question. As needed, it uses intermediate results to refine its queries, consult additional sources, or perform follow-up calculations. The system answers in Chinese and reports the requested results when the data support the analysis. If the available data are insufficient, it explains what information is missing or which relationship between sources cannot be established. Figure~\ref{fig:cdbflow-record} illustrates how an intermediate result is used in a later step of the reference solution.

\begin{figure}[!htbp]
\centering
\setlength{\fboxsep}{6pt}
\fcolorbox{black!22}{black!3}{\begin{minipage}{.93\columnwidth}
\small
\textbf{Question}\par
\cdboriginal{SLA 复盘要用，提示词长度高于中位数的那部分，按推理类型看是怎么分布的}\par
For the SLA review, how are requests with above-median prompt lengths distributed by inference type?
\par\smallskip
\textbf{Reference source}\par
The generative inference request table in the cloud cluster database.
\par\smallskip
\textbf{Step 1. Compute the median prompt length}\par
The median is \(t = 52\).
\par\smallskip
\textbf{Step 2. Count requests by inference type}\par
Keep requests with \texttt{prompt\_length} \(> t\), then group and count them by inference type.\par
The counts are 12,033 for text-to-image, 869 for image-to-image, and 77 for inpainting.
\par\smallskip
\textbf{Reference answer (excerpt)}\par
\cdboriginal{主要集中在 文生图（1.2万条）、图生图（869条）、局部重绘（77条）}\par
Most were text-to-image (about 12,000), followed by image-to-image (869) and inpainting (77).
\end{minipage}}
\caption{Abbreviated reference solution for \texttt{test\_000085}. The median computed in the first step serves as the filter threshold in the second.}
\label{fig:cdbflow-record}
\end{figure}

\subsection{Dataset Construction}
\label{sec:construction}

\paragraph{Database construction.}
We organize public records into 14 SQLite databases with 152 tables and 7,887,248 rows. Four databases contain 117 tables of corporate disclosures and market data collected through AKShare,\footnote{AKShare provides the acquisition interface at \url{https://github.com/akfamily/akshare}. Public disclosures are available at \url{https://www.cninfo.com.cn/}.} including company profiles, financial statements, and operating indicators. The other ten databases contain 35 tables from Alibaba production cluster traces\footnote{\url{https://github.com/alibaba/clusterdata}} and Alibaba Cloud Tianchi datasets,\footnote{Examples include \href{https://tianchi.aliyun.com/dataset/1079}{urban traffic prediction}, \href{https://tianchi.aliyun.com/dataset/149720}{Hangzhou housing listings}, and \href{https://tianchi.aliyun.com/dataset/56}{Taobao display ad clicks}.} covering cloud computing, traffic, telecommunications, housing, retail, and supply chains. Financial statements record company-level values by reporting period, while cluster traces record requests, jobs, or nodes. What each row represents determines which records can be aggregated and which results can be compared across sources.

\begin{table}[h]
\centering
\small
\setlength{\tabcolsep}{3pt}
\begin{tabular}{@{}lrr@{}}
\toprule
Statistic & Train & Test \\
\midrule
Questions & 40,000 & 1,000 \\
Reference DBs / tables & 11 / 110 & 8 / 42 \\
\midrule
Single table & 24,565 (61.4\%) & 659 (65.9\%) \\
Within-DB multi-table & 6,942 (17.4\%) & 171 (17.1\%) \\
Cross-DB & 8,493 (21.2\%) & 170 (17.0\%) \\
\midrule
Easy & 8,147 (20.4\%) & 200 (20.0\%) \\
Medium & 8,183 (20.5\%) & 200 (20.0\%) \\
Hard & 23,670 (59.2\%) & 600 (60.0\%) \\
\midrule
Answerable / unanswerable & 37,600 / 2,400 & 948 / 52 \\
\shortstack[l]{At least two\\reference SQL steps} & 31,853 (79.6\%) & 800 (80.0\%) \\
\bottomrule
\end{tabular}
\caption{Composition of the CDBFlow training and test sets. Percentages are computed within each split.}
\label{tab:cdbflow-composition}
\end{table}

\paragraph{Column annotation and table splits.}
Human experts annotate column roles, identifying measures, entities, time fields, and identifiers for aligning records. The construction program computes null rates, quantiles, and frequent values. Column roles determine which analyses are feasible. For example, a comparison across sources may require an identifier that aligns records for the same entity. Column statistics help the program select entities, dates, and filters that occur in the data. We partition the reference tables before question generation and use the same template inventory to generate questions separately for each split. This split evaluates transfer to held-out reference tables.

\paragraph{Template design and question generation.}
We use GPT-6-Astra to generate 44 task templates, 37 for answerable questions and seven for unanswerable questions. For answerable templates, the program uses the column annotations to select measures, entities, dates, and grouping dimensions. It fills the templates with values from the data and prioritizes tables with fewer candidates. Each template specifies the requested analysis and allows variation in Chinese phrasing and measure names. Answerable tasks cover filtering, aggregation, ranking, period comparisons, and analyses that carry intermediate results across steps, tables, or databases. Unanswerable templates target verifiable gaps, including missing topics, entities, or fields, insufficient time coverage or granularity, and missing links between sources.

\paragraph{Reference solution generation and validation.}
GPT-6-Astra writes and executes the reference SQL for each question, using intermediate results in later queries as needed. It drafts the reference answer from the execution results. We discard answerable candidates if a required query returns no usable records or the requested measure is entirely null. For unanswerable candidates, the queries identify missing data or links. The construction program replays the SQL on the same SQLite snapshots to verify each step's result. GPT-6-Astra checks that the SQL matches the requested population, period, and calculation and that the results support the answer. During dataset construction, three SQL experts audited random samples of 400 training examples and 200 test annotations. An item passed if at least two experts judged its annotations, reference execution, and answer to be correct. The pass rate was 98\% in each audit sample.

\paragraph{Deduplicating and selecting training examples.}
The training generator produces 125,652 candidates. Deduplication by question text removes 0.4\% of the candidates. Deduplication by normalized reference SQL sequence then removes 44.4\% of the remaining candidates, consolidating questions that use the same sequence despite differences in phrasing. We select 40,000 training examples by prioritizing table coverage and accounting for difficulty and answerability. Each example contains the Chinese question and its normalized intent, reference databases and tables, a reference solution, and a Chinese reference answer. The solution records the purpose, dependencies, executable SQL, and query result of each step.

\begin{table*}[!t]
\centering
\footnotesize
\setlength{\tabcolsep}{2.8pt}
\renewcommand{\arraystretch}{1.12}
\begin{tabular}{@{}l*{12}{c}@{}}
\toprule[1.5pt]
 & \multicolumn{2}{c}{Source Selection}
 & \multicolumn{3}{c}{Source Scope} &
 & \multicolumn{6}{c@{}}{Annotation Granularity} \\
\cmidrule(lr){2-3}\cmidrule(lr){4-6}\cmidrule(l){8-13}
Dataset & \shortstack{Select\\DBs} & \shortstack{Select\\tables}
 & \shortstack{Single\\table} & \shortstack{Within-DB\\multi-table} & Cross-DB & Unanswerable
 & \shortstack{Ref.\\DB} & \shortstack{Ref.\\table} & \shortstack{Ref.\\SQL}
 & \shortstack{Solution\\steps} & \shortstack{SQL\\result} & \shortstack{Step-level\\result} \\
\toprule[1.5pt]
TableQA & \benchmarkno & \benchmarkno & \benchmarkyes & \benchmarkno & \benchmarkno & \benchmarkyes & \benchmarkno & \benchmarkyes & \benchmarkyes & \benchmarkno & \benchmarkno & \benchmarkno \\
CSpider & \benchmarkno & \benchmarkyes & \benchmarkyes & \benchmarkyes & \benchmarkno & \benchmarkno & \benchmarkyes & \benchmarkno & \benchmarkyes & \benchmarkno & \benchmarkno & \benchmarkno \\
DuSQL & \benchmarkno & \benchmarkyes & \benchmarkyes & \benchmarkyes & \benchmarkno & \benchmarkno & \benchmarkyes & \benchmarkno & \benchmarkyes & \benchmarkno & \benchmarkno & \benchmarkno \\
CHASE & \benchmarkno & \benchmarkyes & \benchmarkyes & \benchmarkyes & \benchmarkno & \benchmarkno & \benchmarkyes & \benchmarkno & \benchmarkyes & \benchmarkno & \benchmarkno & \benchmarkno \\
SeSQL & \benchmarkno & \benchmarkyes & \benchmarkyes & \benchmarkyes & \benchmarkno & \benchmarkno & \benchmarkyes & \benchmarkno & \benchmarkyes & \benchmarkno & \benchmarkno & \benchmarkno \\
Falcon & \benchmarkno & \benchmarkyes & \benchmarkyes & \benchmarkyes & \benchmarkno & \benchmarkno & \benchmarkyes & \benchmarkno & \benchmarkyes & \benchmarkno & \benchmarkyes & \benchmarkno \\
\textbf{CDBFlow} & \benchmarkyes & \benchmarkyes & \benchmarkyes & \benchmarkyes & \benchmarkyes & \benchmarkyes & \benchmarkyes & \benchmarkyes & \benchmarkyes & \benchmarkyes & \benchmarkyes & \benchmarkyes \\
\toprule[1.5pt]
\end{tabular}
\caption{Comparison of Chinese benchmarks under their original task settings. \benchmarkyes\ indicates a required choice, a covered question type, or an explicitly provided annotation. \benchmarkno\ indicates that the feature is absent or inapplicable.}
\label{tab:cdbflow-comparison}
\end{table*}

\subsection{Dataset Composition}
\label{sec:composition}

Table~\ref{tab:cdbflow-composition} summarizes the training and test sets by source scope, difficulty, answerability, and the number of reference SQL steps.

\paragraph{Source scope.}
We determine source scope from the tables used in the reference solution to compute an answer or check whether the available evidence is sufficient. Single-table questions involve one table. Within-database multi-table questions involve at least two tables in the same database. Cross-database questions involve tables in at least two databases.

\paragraph{Difficulty levels.}
We use the difficulty labels assigned during dataset construction. These labels reflect the required analytical operations, the number and dependencies of reference steps, and the tables and databases involved. For these labels, we count the steps in the reference plans used during construction. The archived SQL traces may include additional queries. In the test set, Easy questions use a single reference step for operations such as filtering, aggregation, and ranking. Medium questions use two or three steps, for instance to combine query results, reuse an intermediate value, or check whether the available data support a request. Hard questions use three or four steps and include analyses such as threshold sensitivity, rank stability across periods, and attribution of changes to contributing groups.

\paragraph{Training set.}
Cross-database questions make up 21.2\% of the training set. Of these questions, 86.9\% are answerable, and 85.0\% of the answerable ones use three databases. A reference solution can identify candidate entities in one database, narrow the set in a second, and retrieve the requested measures from a third. These questions provide training examples in which results from one source determine what to query in another.

\paragraph{Test set.}
The test set contains questions from 39 task templates. Cross-database questions make up 17.0\% of the test set. Of these, 88.2\% are answerable using data from two or three databases. Questions that compare a selected period with the full time range, examine threshold sensitivity or rank stability, or measure concentration among leading entities account for 26.8\% of the test set. Among answerable single-table questions, 73.0\% have at least two reference SQL steps and 69.0\% have an annotated dependency between steps. These dependencies mark where a later calculation uses a value or set of entities obtained earlier.

\subsection{Comparison with Chinese Benchmarks}
\label{sec:cdbflow-comparison}

Table~\ref{tab:cdbflow-comparison} compares the benchmarks by source selection, source scope, inclusion of unanswerable questions, and annotation granularity.

\paragraph{Source selection.}
TableQA \citep{sun2020tableqa} supplies one table per question. CSpider \citep{min2019cspider} and DuSQL \citep{wang2020dusql} supply the target database and leave table selection to the system. CHASE \citep{guo2021chase}, SeSQL \citep{huang2023sesql}, and Falcon \citep{luo2025falcon} follow the same convention. CDBFlow requires systems to select both databases and tables from the full catalog. This reflects a practical setting in which users can describe the measure, population, and period of interest without knowing where the relevant records are stored. The system must find the relevant data, carry out the analysis, and report the results in Chinese.

\paragraph{Source scope and answerability.}
Several Chinese benchmarks include within-database multi-table questions. CDBFlow also includes cross-database questions, where results obtained from one database can determine what to retrieve from another. TableQA includes unanswerable questions defined with respect to the supplied table. In CDBFlow, answerability is defined with respect to the full database collection. Unanswerable questions account for 5.2\% of the test set and assess whether a system can identify what evidence is missing even when it finds related records.

\paragraph{Annotation granularity.}
The reference database and table columns record sources explicitly identified for a question or its solution. CHASE also annotates links from expressions in the question to tables and columns in the schema. Reference SQL records the queries used to compute a result or check the evidence, and SQL results are the recorded outputs of those queries. CDBFlow's reference solutions specify each step's purpose and dependencies and associate intermediate results with the steps that produce them. This makes it possible to tell whether an intermediate value was computed incorrectly or a later step used it incorrectly.
\section{Evaluation Setup and Baseline Results}
\label{sec:evaluation}

\begin{table*}[!t]
\centering
\footnotesize
\setlength{\tabcolsep}{2.5pt}
\begin{tabular}{@{}lccc@{\hspace{5pt}}c@{\hspace{5pt}}ccccc@{}}
\toprule[1.5pt]
 & \multicolumn{3}{c}{Difficulty} & & \multicolumn{3}{c}{Source Scope} & & \\
\cmidrule(lr){2-4}\cmidrule(lr){6-8}
System & Easy & Medium & Hard & & Single table & Within-DB multi-table & Cross-DB & Unanswerable & Overall \\
\toprule[1.5pt]
\multicolumn{10}{@{}l}{\texttt{General-purpose LLMs}} \\
Qwen3.8-27B & 35.23 & 32.80 & 28.54 &  & 25.65 & 36.06 & 45.05 & 32.65 & 30.73 \\
DeepSeek-v4.1-flash & 57.73 & 51.93 & 33.46 &  & 35.93 & 39.68 & 67.95 & 58.77 & 42.01 \\
GPT-6.1-Sol & 66.58 & \textbf{67.72} & \textbf{47.25} &  & \textbf{46.04} & \textbf{57.77} & \textbf{88.20} & \textbf{89.67} & \textbf{55.21} \\
GPT-6-luna & 52.92 & 56.75 & 29.41 &  & 35.64 & 43.77 & 50.65 & 77.69 & 39.58 \\
\toprule[1.5pt]
\multicolumn{10}{@{}l}{\texttt{Text-to-SQL methods}} \\
SDE-SQL & 65.87 & 52.99 & 34.76 &  & 38.16 & 33.73 & 80.66 & 49.90 & 44.63 \\
GBV-SQL & 62.61 & 54.53 & 34.57 &  & 39.11 & 32.98 & 75.07 & 63.17 & 44.17 \\
BASE-SQL & 64.09 & 58.66 & 37.08 &  & 39.87 & 44.36 & 76.09 & 58.73 & 46.80 \\
FGCSQL & 63.06 & 57.27 & 35.72 &  & 38.59 & 43.56 & 74.21 & 63.94 & 45.50 \\
CIR-SQL & \textbf{68.74} & 62.29 & 37.60 &  & 42.49 & 41.23 & 80.71 & 88.06 & 48.77 \\
\toprule[1.5pt]
\end{tabular}
\caption{Final-answer scores (0--100), averaged over five runs per system. Overall weights the three source-scope means by question count. Unanswerable reports the mean for that subset.}
\label{tab:cdbflow-main}
\end{table*}
\subsection{Experimental Setup}
\label{sec:setup}

We use the same 1,000 test questions with held-out reference tables for all evaluations. Given a question in Chinese, a system can consult descriptions of all 152 tables, choose sources, and execute queries. It then answers in Chinese, reporting the requested results for answerable questions (94.8\% of the test set) and explaining the missing data or linkage for unanswerable questions (5.2\%). Each SQL query allows one retry after an initial failure. The system uses the results returned by the SQL executor as context for subsequent reasoning and answer generation.

We compare four general-purpose language models with five existing text-to-SQL methods \citep{sheng2025base,jiang2025fgcsql,chen2026gbv,xie2026sde,wang2026cir}. All five methods use Qwen3.8-27B. We fine-tune SDE-SQL, GBV-SQL, and BASE-SQL on the 40,000 CDBFlow training examples for one epoch. We apply LoRA to all linear layers with rank 32 and scaling parameter $\alpha=64$, using a learning rate of $10^{-6}$ and a training batch size of 16. FGCSQL and CIR-SQL use the published pipelines with Qwen3.8-27B directly at inference. 

The five text-to-SQL methods all receive the full table catalog in their initial input. BASE-SQL, FGCSQL, GBV-SQL, and SDE-SQL shortlist tables before inspecting detailed schemas. CIR-SQL retrieves the ten highest-scoring tables from the full catalog using TF--IDF and cosine similarity. Its intent stage receives their schemas and three question--reference SQL pairs from the CDBFlow training set.

\subsection{Answer Evaluation}
\label{sec:scoring}

Following prior work on question answering and data analysis \citep{zhu2025tableeval,lei2026dacomp,lai2026kramabench,dutta2026condabench,hsu2026webds,chen2026browsecompplus,gan2026cfqa}, we use GPT-6.2-Sol to score the final Chinese answer against the question and reference answer. The judge checks the core conclusion, factual and numerical accuracy, and completeness. It accepts equivalent wording and numerical formats. A correct and complete answer receives full credit regardless of the query path. Errors or omissions reduce the score according to their extent and impact. For unanswerable requests, a clarification receives full credit if it identifies what is missing and meets the criterion for a justified inability to answer. The judge assigns each answer a score from 0.00 to 1.00 at two-decimal precision. Questions carry equal weight within each subgroup. The three source-scope groups partition all 1,000 test questions (Table~\ref{tab:cdbflow-composition}), including the unanswerable subset. On a sample scored by two human annotators, the judge's mean absolute error relative to each annotator was 0.0553 and 0.0603 on the 0--1 scale. Appendix~\ref{app:scoring-prompt} gives the full rubric and the human comparison.

\subsection{Baseline Results}
\label{sec:baseline-results}

\paragraph{Overall answer quality.} Across the nine systems, overall scores range from 30.73 to 55.21 out of 100 (Table~\ref{tab:cdbflow-main}). The five text-to-SQL systems built on Qwen3.8-27B score 44.17--48.77. The general-purpose Qwen3.8-27B system scores 30.73. End-to-end answer quality thus varies across systems that share a backbone.

\paragraph{Computations within and across tables.} In 69.0\% of answerable single-table questions, a reference step uses an earlier result. Within-database multi-table questions can also require aligning records by entity or period. Six of the nine systems score higher on within-database multi-table questions. The other three score higher on single-table questions.

\paragraph{Cross-database and unanswerable questions.} All nine systems score highest on cross-database questions among the three source-scope groups. For each system, the cross-database mean still exceeds the single-table mean when restricted to answerable questions, even under the least favorable allocation of scores to unanswerable questions (Appendix~\ref{app:score-bounds}). Hard questions account for 52.9\% of the cross-database group and 80.1\% of the within-database multi-table group. Section~\ref{sec:diagnostic-value-retrieval} examines what systems retrieve on the staged cross-database questions. On unanswerable questions, GPT-6.1-Sol and CIR-SQL score 89.67 and 88.06, respectively. This group tests whether systems recognize that the available data are insufficient and explain what is missing.

\paragraph{Performance by difficulty.} Hard questions receive the lowest mean score for all nine systems. Seven systems score higher on Easy than on Medium questions. GPT-6.1-Sol and GPT-6-luna score slightly higher on Medium questions. Unanswerable questions account for 26.0\% of the Medium group. Section~\ref{sec:diagnostic-analysis} examines how the systems use the evidence returned by their queries.

\section{Analysis}
\label{sec:diagnostic-analysis}

CDBFlow's reference solutions link each analysis step to its data sources, executable SQL, and intermediate results. For unanswerable questions, the annotations also identify what data are missing or which records cannot be linked as required. We use these annotations to examine one archived run per question for each of the five text-to-SQL baselines. This analysis connects execution failures to the structure of the reference solutions and traces the evidence systems obtain, from whether a substitute table produces the expected result to whether the retrieved values are sufficient to answer the question. We also compare final-answer scores on answerable single-table and cross-database questions under a common difficulty distribution.

\subsection{Execution Failures in Single-Table Analysis}
\label{sec:diagnostic-common-failures}

CDBFlow's single-table questions range from direct lookups to analyses that reuse earlier results. Among 629 answerable single-table questions, 69.0\% have a dependency between reference steps, and 25.4\% have at least two consecutive dependency levels. We count a shared execution failure when at least two baselines record no successful SQL execution on the same question. Shared failures become more frequent as reference dependencies deepen. The same pattern holds when we restrict the comparison to questions from the 22 tables that each contain questions at all three dependency depths.

In the deepest dependency group, most shared failures occur in one task family comprising 106 questions across 25 tables. These questions first identify a period, then find its leading contributors and evaluate the same entities over the full time range. Within this family, the shared failure rate is 30.3\% for questions that refer to the selected period as the \textit{peak date} and 0.0\% for questions with other phrasings. Replaying the first reference query reproduces the archived result for every question in the family with a shared failure. Appendix~\ref{app:diagnostic-dependencies} reports the full breakdown by dependency depth and phrasing. By recording the dependencies within each reference solution, CDBFlow shows which types of multi-step analysis account for recurring failures even when all the required data are in one table.

\subsection{Equivalent Sources for Candidate Selection}
\label{sec:diagnostic-alternative-sources}

CDBFlow's executable reference solutions provide a way to test whether different sources support the same step. For 35 three-database questions that first select companies by industry, we rerun the first reference query with a different source table and the same filter, sort order, and limit. The two tables return identical ordered candidate lists for all 35 questions. The replay tests source equivalence for the screening operation specified in each question.

\begin{figure}[!htbp]
\centering
\includegraphics[width=\columnwidth]{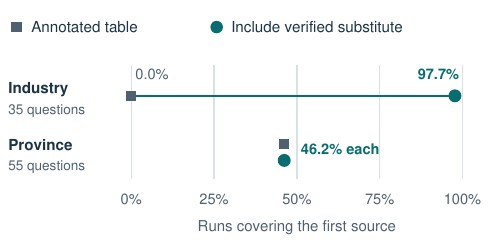}
\caption{First-step source coverage on three-database questions. A run covers a source if a successful query uses it. The two definitions count the reference table alone or include a substitute verified by replay. Percentages use all runs in each question group.}
\label{fig:cdbflow-alternate-sources}
\end{figure}

The five baselines' successful queries on these questions use the annotated first table in 0.0\% of runs. Counting the replay-verified substitute raises coverage of the first source to 97.7\% (Figure~\ref{fig:cdbflow-alternate-sources}). In 93.7\% of runs, a successful query that uses the substitute also returns the full reference shortlist. For a second group of questions that screen companies by registered province, the same replay procedure yields no additional table among those with the required columns (Appendix~\ref{app:diagnostic-alternative-sources}). The coverage measure is therefore unchanged for this group. CDBFlow's reference results can thus verify evidence from an alternative source on a question-by-question basis.

\subsection{Value Retrieval after Entity Selection}
\label{sec:diagnostic-value-retrieval}

Of the 150 answerable cross-database questions, 120 select entities and then look up additional measures. The other 30 use a single reference query to filter, rank, or count entities using data from two databases. For the 120 staged questions, CDBFlow records the reference shortlist and the expected values for each entity. We first check whether the results passed to the answer generator contain the complete reference shortlist. For runs that pass this check, we compare the ranking and lookup values by entity, allowing consistent unit conversion and two-decimal rounding (Appendix~\ref{app:diagnostic-values}).

\begin{figure}[!t]
\centering
\includegraphics[width=\columnwidth]{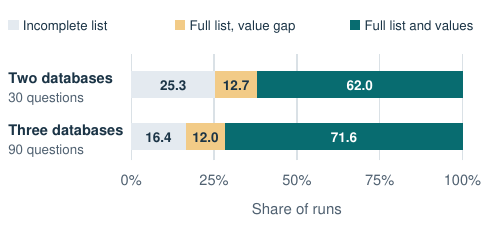}
\caption{Evidence passed to the answer generator on cross-database questions that select entities before retrieving values. Percentages are based on all runs in each question group. A full list contains exactly the reference entities. Value checks compare the returned records with the annotated ranking and lookup results.}
\label{fig:cdbflow-value-evidence}
\end{figure}

Across 90 three-database questions, 83.6\% of runs pass the complete shortlist to the answer generator. Among those runs, 14.4\% fail to reproduce at least one group of reference values, an outcome that occurs on 20 distinct questions. These runs account for 12.0\% of all three-database runs, the denominator used for that group in Figure~\ref{fig:cdbflow-value-evidence}. The two three-database groups show why the steps are useful separately. The industry-screening group has higher shortlist coverage than the province-screening group (94.9\% vs.\ 76.4\%), yet it also has a higher value mismatch rate among runs with a complete shortlist (17.5\% vs.\ 11.9\%). The gap also occurs on the 30 staged two-database questions, where 17.0\% of runs with a complete shortlist fail to reproduce at least one group of reference values. By linking each entity on the shortlist to its expected values, CDBFlow can reveal gaps in the evidence available for the final answer even after the correct entities have been selected.

\subsection{Evidence Gaps in Unanswerable Questions}
\label{sec:diagnostic-unanswerable}

CDBFlow's unanswerable questions specify missing evidence. Across the 52 unanswerable test questions, 69.6\% of runs execute at least one SQL query successfully. For cross-database questions, the annotations distinguish requests missing data on the requested subject from those for which the source records cannot be linked as required.

\begin{table}[!htbp]
\centering
\small
\setlength{\tabcolsep}{3pt}
\begin{tabular}{@{}lrr@{}}
\toprule
Evidence gap & Successful SQL & Nonempty final input \\
\midrule
Missing data & 4.0\% & 4.0\% \\
Missing link & 78.0\% & 68.0\% \\
\bottomrule
\end{tabular}
\caption{Execution and answer-generator input on unanswerable cross-database questions. Each row covers ten questions and all five baselines.}
\label{tab:cdbflow-diagnostic-unanswerable}
\end{table}

Every question in the missing-link group has at least one run with nonempty results (Table~\ref{tab:cdbflow-diagnostic-unanswerable}). In these cases, deciding whether the question is answerable requires checking whether the records can be linked at the requested level. The reference annotations identify the missing relationship and provide a basis for checking whether the final answer explains it.

\subsection{Cross-Database Scores and Difficulty}
\label{sec:diagnostic-scope-difficulty}

Cross-database scores exceed single-table scores for all nine systems in Table~\ref{tab:cdbflow-main}. To assess how answerability and difficulty affect this comparison, we derive bounds on the mean scores of answerable questions under a common difficulty distribution. Among answerable questions, 59.3\% of single-table questions and 60.0\% of cross-database questions are labeled Hard. The bounds use the source-scope means and the unanswerable-question mean reported in the main results (Appendix~\ref{app:difficulty-adjustment}).

The cross-database lower bound exceeds the single-table upper bound for all nine systems. The smallest conservative gap is 3.04 points, and the gap exceeds 20 points for seven systems. The ordering also holds when we use either group's difficulty distribution as the common weights.

Among answerable questions, staged entity selection and lookup account for 80.0\% of the cross-database group. The single-table group spans 25 templates, including threshold sensitivity, rank stability, and concentration analysis. CDBFlow's task labels put the score gap in context by showing which analyses each source group requires. The mix of analytical tasks remains relevant to interpreting the gap after the comparison accounts for answerability and difficulty.

\section{Related Work}
\label{sec:related-work}

\paragraph{Question--SQL annotations.}
Spider and CSpider pair questions with reference SQL to evaluate generalization across database schemas \citep{yu2018spider,min2019cspider}. BIRD emphasizes grounding in database values, and TableQA tests value grounding and answerability given a table \citep{li2023bird,sun2020tableqa}. DuSQL expands coverage of row and column calculations, while Falcon provides executable reference SQL for queries over enterprise schemas \citep{wang2020dusql,luo2025falcon}. These resources support evaluating query generation against reference SQL or its execution results.

\paragraph{Context-dependent query annotations.}
CoSQL annotates database dialogues with queries and system responses, supporting evaluation of both query generation and result communication \citep{yu2019cosql}. CHASE and SeSQL pair sequences of Chinese questions with SQL to test how systems interpret follow-up requests that depend on earlier turns \citep{guo2021chase,huang2023sesql}.

\paragraph{Analytical workflows and reference results.}
Spider 2.0 annotates enterprise workflows with reference SQL and evaluation scripts \citep{lei2025spider2}. STARQA supplies structured reference answers and the SQL and Python code used to compute them \citep{maddela2025starqa}. DAB pairs cross-database questions with reference answers and question-specific validators to evaluate agents working across heterogeneous sources \citep{ma2026dab}.

\paragraph{CDBFlow.}
CDBFlow brings source discovery and step-level evaluation together for Chinese database question answering. Systems select databases and tables from the full catalog, then carry out the requested analysis. Executable reference SQL and intermediate results let researchers check what evidence a system retrieved and how it supports the final answer. For unanswerable questions, the annotations specify the missing data or links between sources. Table~\ref{tab:cdbflow-comparison} compares these task settings and annotations with those of existing Chinese benchmarks.

\section{Conclusion}
CDBFlow evaluates Chinese database question answering on held-out reference tables, from source discovery across the full catalog to final-answer delivery. Its ground-truth annotations link executable SQL and intermediate results to the reference answer, capturing dependencies even within single-table analyses. On cross-database questions, replaying reference SQL can verify alternative sources, while intermediate results help check which entities were selected and which values were retrieved. For unanswerable questions, the annotations identify the missing data or links between sources.

\section*{Limitations}
Like most prior benchmarks for database question answering, CDBFlow uses SQL to query relational data. Its task and annotation design could be extended to other database types, such as document stores, by adapting the query interface and recording the results of each step. An extension could also include questions that require both relational and non-relational sources, testing whether systems can select the appropriate query interface for each source and combine the results into a final answer.

\bibliography{custom}

\clearpage
\appendix
\section*{Appendix}

\section{Answer Evaluation Prompt}
\label{app:scoring-prompt}

We used the Chinese prompt. The text below is its English translation. The three placeholders take the original question, the reference answer, and the candidate answer.

\begin{quote}
\small
You are an objective and rigorous answer-quality evaluator. Your task is to assess whether the candidate's response answers the question correctly in meaning. Evaluate the content independently of writing style.

\textbf{Evaluation principles}
\begin{enumerate}
\item Use the facts, values, scope, conditions, and main conclusions in the reference answer as the primary basis for judgment.
\item Accept equivalent expressions, different wording, reasonable differences in numerical format, and additional details that leave the conclusion intact.
\item Penalize factual errors, missing key conclusions, irrelevant responses, unsupported inferences, and contradictions with the reference answer.
\item For an unanswerable question, mark an answer as correct only if it explicitly and reasonably states that the question cannot be answered or that the data are insufficient.
\item Give equivalent content the same consideration across answer lengths and wording choices.
\end{enumerate}

\textbf{Score bands}
\begin{description}
\item[1.00] The main conclusion is fully correct, and the key facts and numbers agree with the reference answer.
\item[0.75--0.99] The answer is broadly correct, with minor omissions or discrepancies that leave the main conclusion intact.
\item[0.50--0.74] The answer is partly correct, with a substantial omission, ambiguity, or local error.
\item[0.01--0.49] The answer contains little relevant or correct information, and its main conclusion is incorrect or substantially incomplete.
\item[0.00] The answer is wholly incorrect, irrelevant, contradictory to the reference answer, or missing an effective response.
\end{description}

\textbf{Output format.} Return a single valid JSON object of the form \texttt{\{"score": 0.00\}}. The value of \texttt{score} must be a number between 0 and 1 with two decimal places. Return the JSON object alone.

\textbf{Question} \texttt{\{\{ query \}\}}\\
\textbf{Reference} \texttt{\{\{ reference \}\}}\\
\textbf{Candidate} \texttt{\{\{ candidate \}\}}
\end{quote}

\subsection{Agreement with Human Scores}
\label{app:human-scoring}

Two human annotators scored the same sample of 100 candidate answers using the same rubric. Table~\ref{tab:cdbflow-human-scoring} shows the pairwise mean absolute error (MAE) and mean signed difference on the 0--1 scale. We compute the signed difference as the first rater's score minus the second's, averaged over answers.

\begin{table}[!ht]
\centering
\small
\begin{tabular}{@{}lrr@{}}
\toprule
Rater pair & MAE & Bias \\
\midrule
GPT-6.2-Sol vs. Annotator 1 & 0.0553 & $+0.023$ \\
GPT-6.2-Sol vs. Annotator 2 & 0.0603 & $+0.035$ \\
Annotator 1 vs. Annotator 2 & 0.0397 & $+0.012$ \\
\bottomrule
\end{tabular}
\caption{Agreement between the final-answer judge and two human annotators on the same sampled answers.}
\label{tab:cdbflow-human-scoring}
\end{table}

\subsection{Bounds on Answerable-Question Scores}
\label{app:score-bounds}

To check whether the cross-database and single-table comparison in Table~\ref{tab:cdbflow-main} persists among answerable questions, we bound their means using the reported source-scope scores. For a group with $n$ questions, $u$ unanswerable questions, and displayed mean $m$, the answerable mean lies between $(n(m-0.005)-100u)/(n-u)$ and $n(m+0.005)/(n-u)$. These bounds assign extreme scores of 100 or 0 to unanswerable questions and account for rounding to two decimal places. Across all nine systems, the lower bound for cross-database questions exceeds the upper bound for single-table questions. The smallest gap between the bounds is 6.71 points when rounded down.

\subsection{Difficulty-Adjusted Score Bounds}
\label{app:difficulty-adjustment}

For source group $g$ and difficulty level $d$, let $n_{gd}$ and $x_{gd}$ be the number and score sum of answerable questions. Let $u_g$ and $y_g$ be the corresponding quantities for unanswerable questions in group $g$. Each score sum lies between zero and 100 times its question count. The reported source-scope mean constrains the combined total of the answerable score sums and $y_g$, allowing for rounding by $0.005$ points. The unanswerable mean constrains $y_g$ with the same rounding allowance. For example, the total unanswerable score minus the maximum subtotal outside group $g$ gives a lower bound for $y_g$.

For each group, we find the minimum and maximum weighted average of the difficulty-level means $x_{gd}/n_{gd}$ subject to these constraints. In Easy, Medium, and Hard order, the pooled weights are $(200,116,463)/779$. Subtracting the upper bound for the single-table group from the lower bound for the cross-database group gives a conservative minimum difference. Table~\ref{tab:cdbflow-difficulty-adjusted} reports these differences. We obtain the same ordering using weights of $(170,86,373)/629$ or $(30,30,90)/150$, the distributions of the two groups individually.

\begin{table}[!htbp]
\centering
\small
\setlength{\tabcolsep}{4pt}
\begin{tabular}{@{}lrr@{}}
\toprule
System & Observed gap & Lower bound \\
\midrule
Qwen3.8-27B & 19.40 & 6.30 \\
DeepSeek-v4.1-flash & 32.02 & 20.59 \\
GPT-6.1-Sol & 42.16 & 37.21 \\
GPT-6-luna & 15.01 & 3.04 \\
SDE-SQL & 42.50 & 31.78 \\
GBV-SQL & 35.96 & 25.61 \\
BASE-SQL & 36.22 & 25.59 \\
FGCSQL & 35.62 & 25.25 \\
CIR-SQL & 38.22 & 30.45 \\
\bottomrule
\end{tabular}
\caption{Cross-database minus single-table mean scores in points. The observed gap uses all questions in each source group. The lower bound restricts the comparison to answerable questions at a common difficulty distribution and is rounded down to two decimal places.}
\label{tab:cdbflow-difficulty-adjusted}
\end{table}

\section{Diagnostic Protocol and Additional Results}
\label{app:diagnostic-rules}

We align the five baseline archives to the 1,000 test questions by exact question text. Each archive contains one run per question. Source checks use catalog-qualified table names in successful SQL. For evidence passed to the answer generator, we use the query results explicitly recorded in the input to the final-answer stage.

\subsection{Step Dependencies}
\label{app:diagnostic-dependencies}

We assign depth zero to reference steps with no predecessors. The depth of a dependent step is one plus the largest depth of its predecessors. The maximum depth in a reference solution defines its group. A single SQL statement can implement several logical reference steps. We count a shared failure at the question level when at least two baselines record no successful SQL.

\begin{table}[!htbp]
\centering
\small
\setlength{\tabcolsep}{3pt}
\begin{tabular}{@{}lrr@{}}
\toprule
Reference depth & Questions & Shared failures \\
\midrule
No dependencies & 195 & 1.0\% \\
One level & 274 & 2.9\% \\
Two or more levels & 160 & 6.9\% \\
\midrule
\multicolumn{3}{@{}l}{\textit{Task family with period selection (106 questions)}} \\
\textit{Peak date} phrasing & 33 & 30.3\% \\
Other phrasings & 73 & 0.0\% \\
\bottomrule
\end{tabular}
\caption{Shared execution failures on answerable single-table questions. The second block is a subset of the deepest dependency group.}
\label{tab:cdbflow-dependency-failures}
\end{table}

All three depth groups occur on 22 of the same individual tables. Restricted to those tables, the rates are 0.0\%, 2.3\%, and 7.3\% in order of increasing depth. The period-selection task family accounts for 10 of the 11 shared failure questions in the deepest single-table group. We replayed the first reference query for all 31 answerable questions with both a reference dependency and a shared failure (19 single-table and 12 within-database multi-table questions). All replays reproduced the archived result on the read-only database snapshots.

\subsection{Alternative Data Sources}
\label{app:diagnostic-alternative-sources}

For the first step in each of the 90 three-database questions, we consider alternative tables in the same database that contain both the filter column and the entity identifier. The replay changes only the source table and checks equality of the ordered entity list. The industry-based group has one substitute that passes this check on all 35 questions. Among the 55 questions in the registered-province group, 46.2\% of runs access the first reference table. Any coverage reported for this group uses the annotated table, since the same-column replay finds no additional source. The logged-query check for the full reference shortlist requires a complete result with exactly those entity identifiers.

\newpage
\subsection{Intermediate Query Results}
\label{app:diagnostic-values}

The 120 questions used here explicitly request entity identifiers. We recover the shortlist from the reference ranking step and align numeric values by entity. A run enters the value comparison if a complete result in the answer generator's input contains exactly the reference identifiers. This covers 112 runs on two-database questions and 376 runs on three-database questions. The matching procedure compares whole numeric columns in the aligned entity order, with a single scaling factor across the entities in a column. It checks the ranking and lookup values against the corresponding reference results. With an absolute tolerance of approximately half a unit at the fourth decimal place, 22.6\% of eligible three-database runs fail to reproduce at least one group of values. With the two-decimal tolerance used in Section~\ref{sec:diagnostic-value-retrieval}, this proportion is 14.4\%.

\subsection{Answerability Diagnostics}
\label{app:diagnostic-refusal}

We use the annotated reason for unanswerability to distinguish missing subject data from a missing join path. A successful SQL execution is any query recorded as successful in a run. A nonempty final input contains a successful result with at least one non-null value in the final-answer stage's logged input. Across the full set of unanswerable questions, 181 of 260 runs execute SQL successfully; 94 of those successful runs have nonempty results in that input. For the two cross-database groups, each denominator is 50 runs. The execution and input measures supplement the final-answer rubric in Section~\ref{sec:scoring}.

\end{document}